\documentclass{article}

\usepackage[main, final]{neurips_2026}
\usepackage[utf8]{inputenc} 
\usepackage[T1]{fontenc}    
\usepackage{hyperref}       
\usepackage{url}            
\usepackage{booktabs}       
\usepackage{amsfonts}       
\usepackage{nicefrac}       
\usepackage{microtype}      
\usepackage{xcolor}         

\usepackage{amsmath,amssymb,mathtools}
\usepackage{graphicx}
\usepackage{subcaption}

\newcommand{\delh}{\Delta h}
\newcommand{\Tmap}{T}
\newcommand{\res}{r}
\newcommand{\teacher}{\mathrm{fp}}
\newcommand{\quant}{\mathrm{q}}
\newcommand{\kl}{\mathrm{KL}}
\newcommand{\norm}[1]{\left\lVert #1 \right\rVert}

\title{
Residual Geometry as a Diagnostic for Hidden Failure Modes\\
in Fast Language Model Compression
}

\author{%
  Jun-Sik Yoo\\
  Department of Physics\\
  Korea University\\
  Seoul, Korea, 02846 \\
  \texttt{junsik@korea.ac.kr} \\
}

\begin{document}
\maketitle

\begin{abstract}
Low-bit quantization is usually judged by whether the compressed model still works: perplexity, output KL, downstream accuracy, or layer reconstruction error. These metrics are useful, but they can hide which part of the internal computation was preserved. We study 4-bit language-model compression by decomposing each transformer layer update into a teacher-fixed predictable drift and a drift-subtracted residual. On Llama-3.1-8B with NF4 quantization, moving the quantized residual toward the corresponding full-precision teacher residual reduces teacher-to-model output KL, while removing, shuffling, or randomizing the residual sharply worsens it. The same intervention improves teacher-faithful multiple-choice distributions on PIQA and ARC-Easy. Finally, low-frequency modes of a teacher-residual graph recover part of the oracle correction gain, suggesting that residual-update structure is a useful target for future compression methods.
\end{abstract}

\section{Introduction}

Low-bit quantization is central to fast language-model deployment. It reduces memory footprint and can improve inference throughput when supported by efficient kernels. Scientific workflows increasingly use compressed language models, motivating diagnostics of internal computation, although we do not evaluate scientific workloads directly. We do not evaluate scientific workloads directly; they motivate the broader need for compression diagnostics that distinguish aggregate fidelity from preservation of internal computation.

Most post-training quantization methods are evaluated by perplexity, downstream accuracy, output KL, or layer reconstruction error. These metrics answer whether a compressed model remains close to a full-precision model, but they do not identify which component of a layer update was preserved. We ask a more diagnostic question: \emph{what part of the layer-update geometry is damaged by low-bit quantization?}

For hidden state $h_l$ at layer $l$, define the layer update
\begin{equation}
    \delh_l = h_{l+1} - h_l .
\end{equation}
We fit a teacher-fixed map $\Tmap_l$ that predicts the dominant update from the current hidden state, and define a drift-subtracted residual
\begin{equation}
    \delh_l = \Tmap_l(h_l) + \res_l .
    \label{eq:decomp}
\end{equation}
The map $\Tmap_l$ is a centered ridge map fit only on full-precision teacher activations. We then apply the same fixed map to the quantized model, placing teacher and quantized updates in the same diagnostic coordinate system.

Our main result is that the residual component is behaviorally relevant. At Llama-3.1-8B layer 29 under 4-bit NF4 quantization, replacing the quantized residual by a structured interpolation toward the teacher residual reduces output KL, while removal, token shuffling, and random same-norm controls worsen it. This suggests that the residual is not merely a small leftover hidden by the bulk update: its token-aligned structure matters for behavior.

This work is diagnostic. We do not propose a deployable quantizer. Instead, we identify a failure mode that may guide future mixed-precision, calibration, or correction schemes: limited compression budget should be spent on behaviorally relevant residual-update structure, not only on raw weight or activation error.

\paragraph{Related work.}
Post-training quantization methods such as LLM.int8, GPTQ, SmoothQuant, NF4/QLoRA, and AWQ show that low-precision inference can preserve high-level model quality when quantization is aware of activation structure, outliers, or approximate reconstruction objectives~\citep{NEURIPS2022_c3ba4962,frantar2023gptqaccurateposttrainingquantization,pmlr-v202-xiao23c,dettmers2023qlora,MLSYS2024_42a452cb}. Recent work also shows that low-bit quantization errors can be input-dependent and related to late residual stream behavior~\citep{chang-etal-2025-inputs}. Our contribution is complementary: we analyze the geometry of the layer update itself and separate a dominant teacher-fixed drift from a residual component that is hidden by aggregate update metrics.

\section{Residual-Geometry Diagnostic}

For each layer $l$, we fit a centered ridge map
\begin{equation}
    \Tmap_l(h) = (h-\mu_h)B_l + \mu_{\Delta h},
\end{equation}
where $B_l$ is fit on full-precision teacher activations and layer updates. The teacher residual and quantized residual are
\begin{equation}
    \res_l^{\teacher} = \delh_l^{\teacher} - \Tmap_l(h_l^{\teacher}),
    \qquad
    \res_l^{\quant} = \delh_l^{\quant} - \Tmap_l(h_l^{\quant}).
\end{equation}
The residual is an analysis object, not a learned module in the transformer. It measures the component of the layer update not explained by the teacher-fixed predictable drift.

To test whether this residual matters, we intervene during a quantized forward pass. At layer $l$, we replace the quantized residual by
\begin{equation}
    \res_l^{\mathrm{patch}}(\alpha)
    =
    (1-\alpha)\res_l^{\quant}
    +
    \alpha \res_l^{\teacher},
    \label{eq:patch}
\end{equation}
and continue the forward pass from
\begin{equation}
    h_{l+1}^{\mathrm{patch}}
    =
    h_l^{\quant}
    +
    \Tmap_l(h_l^{\quant})
    +
    \res_l^{\mathrm{patch}}(\alpha).
\end{equation}
We compare this structured correction with three controls: removing the residual, shuffling teacher residuals across token positions, and replacing residuals by random same-norm vectors. We evaluate teacher-to-model output KL,
\begin{equation}
D_{\kl}\!\left(p_{\teacher}(\cdot \mid x)\,\|\,p_{\mathrm{patch}}(\cdot \mid x)\right),
\end{equation}
averaged over non-padding next-token positions.

\section{Experiments and Results}

\paragraph{Setup.}
The main experiment uses Llama-3.1-8B as the full-precision teacher and the same checkpoint loaded with BNB NF4 4-bit quantization as the compressed model. We focus on layer 29 out of 32 blocks: this layer is late enough to affect output distributions, but remains compatible with residual transplantation; see Section~\ref{sec:limitations}. The teacher-fixed ridge map is fit on approximately $3.3\times 10^4$ WikiText-2 training token positions. On held-out tokens, the map has validation $R^2=0.922$ and update cosine $0.958$, capturing the bulk update while leaving a nonzero residual.

\begin{figure}[t]
    \centering
    \includegraphics[width=0.90\linewidth]{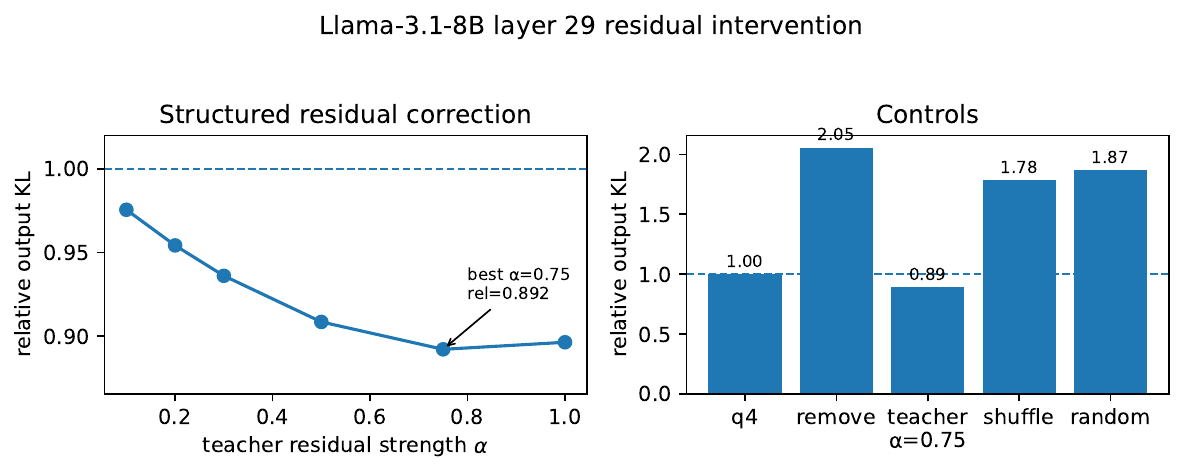}
    \caption{
    Residual interventions at Llama-3.1-8B layer 29. Structured teacher-residual correction reduces output KL, while residual removal, token shuffling, and random same-norm controls worsen it.
    }
    \label{fig:output_intervention}
\end{figure}

\paragraph{Residual interventions reduce output KL.}
Figure~\ref{fig:output_intervention} and Table~\ref{tab:main_intervention} show the main intervention result on 128 WikiText-2 validation texts, corresponding to 9,889 evaluated token positions. The q4 baseline has mean token KL $0.07794$ to the full-precision teacher. Removing the residual increases KL by a factor of $2.06$. In contrast, moving the q4 residual toward the teacher residual reduces KL, with the best fixed intervention at $\alpha=0.75$ giving KL $0.06953$, a relative KL of $0.892$. Token-shuffled and random same-norm residual controls at the same strength increase KL to $1.785$ and $1.866$ times the q4 baseline. Thus the benefit is not explained by residual magnitude alone; it depends on token-aligned residual structure.

\begin{table}[t]
\centering
\small
\caption{
Output intervention at Llama-3.1-8B layer 29 under NF4 q4 quantization.
}
\label{tab:main_intervention}
\begin{tabular}{lrr}
\toprule
Condition & Mean token KL & Relative to q4 \\
\midrule
q4 baseline & 0.07794 & 1.000 \\
Remove residual & 0.16014 & 2.055 \\
Teacher residual, $\alpha=0.30$ & 0.07295 & 0.936 \\
Teacher residual, $\alpha=0.50$ & 0.07081 & 0.909 \\
Teacher residual, $\alpha=0.75$ & \textbf{0.06953} & \textbf{0.892} \\
Shuffle residual, $\alpha=0.75$ & 0.13909 & 1.785 \\
Random same-norm residual, $\alpha=0.75$ & 0.14543 & 1.866 \\
\bottomrule
\end{tabular}
\end{table}

\paragraph{Downstream choice distributions also move toward the teacher.}
We next evaluate multiple-choice probes. For prompt $c$ and answer choices $\{a_j\}$, we compute each choice score as conditional log-likelihood $s_j=\log p(a_j\mid c)$ and compare the resulting softmax choice distribution to the teacher choice distribution using choice KL. This is a teacher-faithfulness probe rather than a leaderboard evaluation.

Table~\ref{tab:downstream} summarizes PIQA and ARC-Easy. On teacher-correct examples, structured residual correction modestly but consistently reduces choice KL, while residual removal strongly worsens it. Boundary subsets, where the full-precision teacher predicts the gold answer but q4 does not, are small but sensitive: on ARC-Easy boundary examples, residual correction reduces choice KL to $0.761$ of baseline and recovers some lost decisions. Accuracy changes are modest on the full sets because q4 already agrees with the teacher on many examples.

\begin{table}[t]
\centering
\small
\caption{
Downstream choice-distribution interventions. We report teacher-to-model choice KL relative to the q4 baseline and accuracy before/after the best residual correction.
}
\label{tab:downstream}
\begin{tabular}{llrrrr}
\toprule
Task & Subset & $n$ & Rel. KL & Remove rel. & Acc. q4 $\rightarrow$ patch \\
\midrule
PIQA & All & 1838 & 0.940 & 2.398 & 0.801 $\rightarrow$ 0.804 \\
PIQA & Teacher-correct & 1490 & 0.938 & 2.527 & 0.974 $\rightarrow$ 0.977 \\
PIQA & Boundary & 39 & 0.941 & 2.090 & 0.000 $\rightarrow$ 0.154 \\
ARC-Easy & All & 570 & 0.961 & 2.418 & 0.770 $\rightarrow$ 0.775 \\
ARC-Easy & Teacher-correct & 450 & 0.970 & 2.425 & 0.960 $\rightarrow$ 0.969 \\
ARC-Easy & Boundary & 18 & 0.761 & 1.025 & 0.000 $\rightarrow$ 0.389 \\
\bottomrule
\end{tabular}
\end{table}

\paragraph{Recoverable error has collective residual structure.}
The full teacher-residual intervention is an oracle probe. We therefore ask whether part of the recoverable residual quantization error is organized in a lower-dimensional collective basis. Let
\begin{equation}
    \Delta R = R^{\teacher} - R^{\quant}
\end{equation}
be the residual quantization error over token positions. We build a $k$-nearest-neighbor graph on teacher residual directions, form the normalized graph Laplacian, and project $\Delta R$ onto the lowest graph-frequency modes. We compare low-frequency modes with high-frequency modes and random orthonormal token-space subspaces of the same dimension.

Table~\ref{tab:spectral} shows that low-frequency modes recover a nontrivial part of the oracle correction gain. With $K=128$, low-frequency modes reduce KL from $0.08459$ to $0.08240$, recovering $29.5\%$ of the full-delta gain. High-frequency modes recover only $2.8\%$, and random modes recover $12.3\%$. This is initial evidence that part of the behaviorally useful quantization error is not independent microscopic noise, but is organized as a smooth collective deformation on the teacher residual graph.

\begin{table}[t]
\centering
\small
\caption{
Spectral residual-mode correction. Recovery is measured relative to the full oracle residual-correction gain.
}
\label{tab:spectral}
\begin{tabular}{lrrrr}
\toprule
Patch & Mean KL & Rel. KL & Gain recovery & $\norm{\Delta R_K}/\norm{\Delta R}$ \\
\midrule
q4 baseline & 0.08459 & 1.000 & 0.0\% & -- \\
Full delta & 0.07719 & 0.913 & 100.0\% & 1.000 \\
Low-frequency $K=64$ & 0.08261 & 0.977 & 26.8\% & 0.441 \\
Low-frequency $K=128$ & 0.08240 & 0.974 & 29.5\% & 0.508 \\
High-frequency $K=128$ & 0.08438 & 0.998 & 2.8\% & 0.238 \\
Random $K=128$ & 0.08367 & 0.989 & 12.3\% & 0.255 \\
\bottomrule
\end{tabular}
\end{table}

\section{Implications and Limitations}
\label{sec:limitations}

These results suggest that low-bit compression can preserve the dominant layer-update drift while damaging a smaller residual component that still matters for output distributions and downstream choices. For fast model compression, residual geometry provides a diagnostic beyond aggregate fidelity: during offline calibration, it could identify layers or residual directions that warrant mixed precision or correction capacity.

The proposed interventions are oracle probes. They use full-precision teacher residuals at the same input positions and are not deployable inference algorithms. The main behavioral results are from one model family, Llama-3.1-8B, one quantization backend, NF4 q4, and one late intermediate layer. We also find a trajectory-compatibility caveat: at layer 31, direct 
teacher-residual transplantation worsened KL (relative KL $1.23$ at 
$\alpha=0.3$, $2.36$ at $\alpha=0.75$), confirming that the useful object 
is residual structure expressed at compatible layers, not a raw teacher 
vector copied freely across trajectories.

The spectral experiment is also initial. Low-frequency modes recover more KL than high-frequency and random controls, but they also capture more residual-error norm. Stronger conclusions require larger token sets, energy-matched controls, multiple random seeds, and additional models. Nevertheless, the evidence supports a practical diagnostic claim: quantization damage is not purely uniform coordinate noise. It contains behaviorally relevant residual structure that aggregate metrics can miss.

\paragraph{Conclusion.}
We introduced a teacher-fixed residual-geometry diagnostic for low-bit language-model compression. On Llama-3.1-8B NF4 q4, structured residual correction reduces output KL, while removal, shuffling, and randomization degrade behavior. The same intervention improves teacher-faithful multiple-choice distributions, and low-frequency residual modes recover part of the oracle correction. These findings motivate residual-aware diagnostics for fast compression.

\begin{ack}
JY was supported by Brain Pool program funded by the
Ministry of Science and ICT through the National Research
Foundation of Korea (RS-2025-16322971).
\end{ack}

\bibliographystyle{plainnat}
\bibliography{ref}

\end{document}